\documentclass[letterpaper]{article}
\usepackage[preprint]{aaai2027}
\usepackage[hyphens]{url}
\usepackage{graphicx}
\usepackage{natbib}
\usepackage{caption}
\usepackage{amsmath}
\usepackage{algorithm}
\usepackage{algorithmic}

\usepackage{colortbl}
\definecolor{lightgreen}{rgb}{0.886,0.941,0.851}

\usepackage{newfloat}
\usepackage{listings}
\DeclareCaptionStyle{ruled}{labelfont=normalfont,labelsep=colon,strut=off}
\floatstyle{ruled}
\newfloat{listing}{tb}{lst}{}
\floatname{listing}{Listing}

\usepackage{booktabs}
\usepackage{multirow}

\title{ASA-Prune: Adaptive Frame Sampling and Token Allocation via Query-Frame Affinity for Video LLMs}
\author{
    Xifeng Xue\textsuperscript{\rm 1},
    Xiaokang Wang\textsuperscript{\rm 2},
    Xinke Li\textsuperscript{\rm 1},
    Ming-Ming Cheng\textsuperscript{\rm 1},
    Guolei Sun\textsuperscript{\rm 1}\corresponding
}
\affiliations{
    \textsuperscript{\rm 1}College of Computer Science, Nankai University, Tianjin, China\\
    \textsuperscript{\rm 2}Nanjing University of Posts and Telecommunications, Nanjing, China\\
    xue.xifeng@mail.nankai.edu.cn
}

\begin{document}

\maketitle

\begin{abstract}
Recent Video Large Language Models (LLMs) generate a massive number of visual tokens, making inference highly expensive. Existing pruning methods typically rely on uniform frame sampling followed by global token pruning, which ignores query relevance and frame-level information, leading to suboptimal accuracy-efficiency trade-offs. This paper presents ASA-Prune, a novel training-free pruning framework for Video LLMs driven by query-frame affinity. ASA-Prune consists of two key components. First, we introduce Query-guided Adaptive Frame Sampling (QAFS), which dynamically selects a variable number of informative frames from the input video. By progressively sampling frames until the cumulative query-frame affinity reaches a predefined threshold, QAFS effectively filters out query-irrelevant and redundant frames before visual encoding. Second, we propose Query-guided Token Budget Allocation (QTBA), which formulates token distribution as a dynamic programming problem to assign higher token budgets to frames with stronger query affinity and lower budgets to less informative ones. Tokens are then pruned independently within each frame. Extensive experiments on two Video LLMs across five challenging benchmarks demonstrate the effectiveness of ASA-Prune. Notably, on LLaVA-OneVision-7B with only 10\% token retention, ASA-Prune achieves 100.6\% of the vanilla model’s average accuracy while consuming merely 14.3\% of the original FLOPs. It also significantly reduces Time-To-First-Token, offering a superior accuracy-efficiency trade-off.
\end{abstract}

\begin{links}
    \link{Code}{https://github.com/EMVision-NK/ASA-Prune}
\end{links}

\section{Introduction}

Video large language models (Video LLMs) extend multimodal reasoning from static images to temporally structured videos, supporting question answering about actions, events, and long-range dependencies~\cite{zhang2023videollama,maaz2024videochatgpt,lin2024videollava}. 
Specifically, a Video LLM samples frames from a video, encodes each frame into visual tokens, and concatenates these tokens to form the visual context for the large language model~\cite{li2024llamavid,jin2024chatunivi}. 
However, their practical deployment is hindered by substantial computational inefficiency~\cite{gao2026quietprune,li2026transprune,sun2026ifprune}. 
For videos containing a large number of frames, the vision encoder encodes every sampled frame into visual tokens, incurring considerable computational cost and latency~\cite{li2025f16,song2024moviechat,shen2024longvu}. 
Moreover, the visual tokens produced by all encoded frames form a long visual context for the large language model, significantly increasing prefill latency~\cite{kim2026liteframe,ye2025atpllava,zhang2026hybrid}.

\begin{figure}[t]
   \centering
    \includegraphics[width=\linewidth]{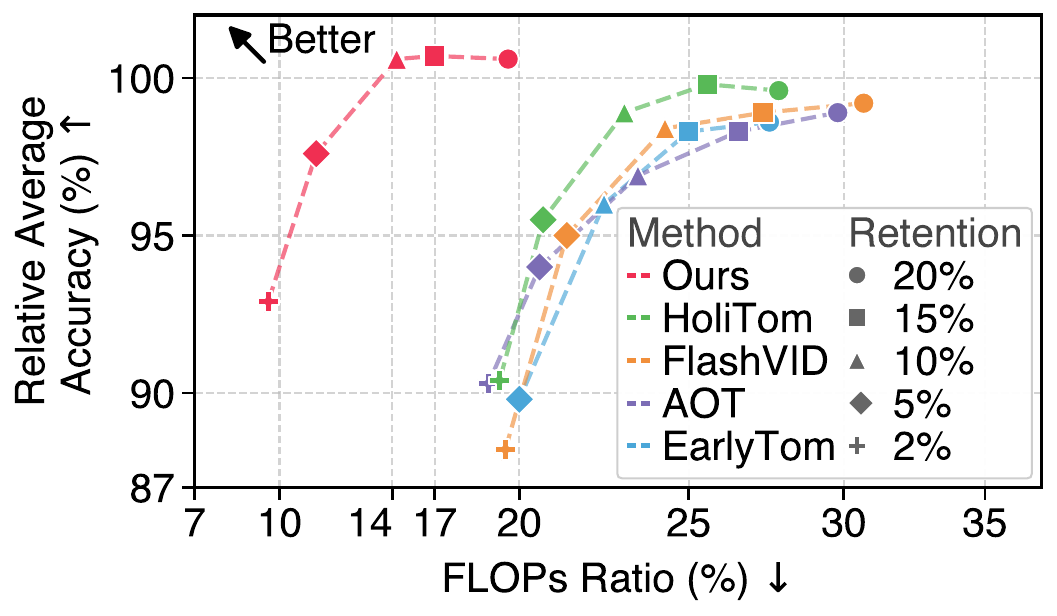}
    \caption{Accuracy--efficiency trade-off across visual token budgets. Relative average accuracy over five video benchmarks versus total FLOPs on LLaVA-OneVision-7B across five retention ratios. ASA-Prune maintains high relative accuracy with substantially lower FLOPs.}
    \label{fig:flops_tradeoff}
\end{figure}

\begin{figure}[t]
    \centering
    \includegraphics[width=\linewidth]{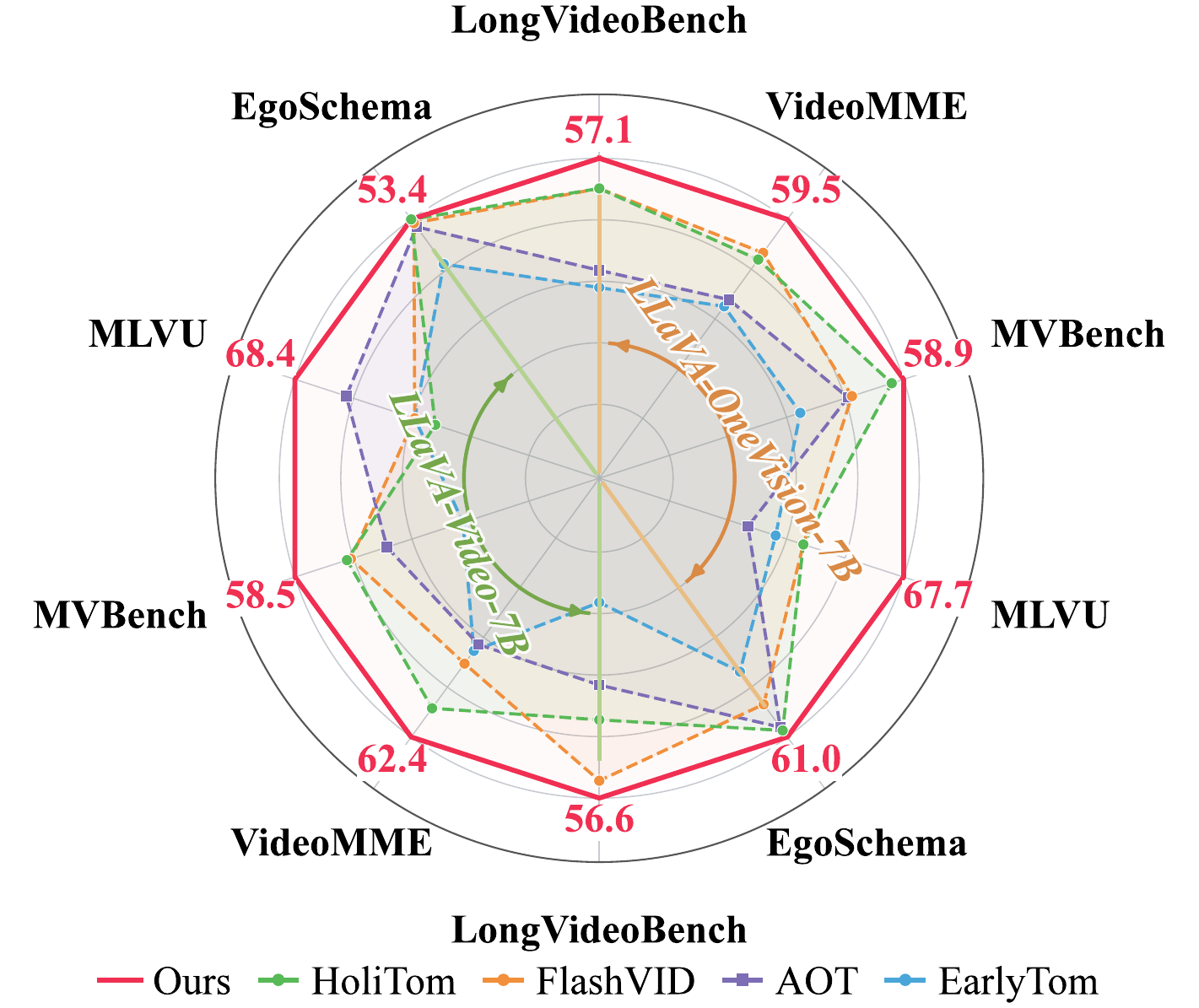}
    \caption{Benchmark-wise performance at 10\% token retention. Accuracy on five video benchmarks for LLaVA-OneVision-7B and LLaVA-Video-7B, represented by the right and left semicircles, respectively. ASA-Prune achieves consistently strong performance across both models.}
    \label{fig:benchmark_radar}
\end{figure}

Given an input video and a query, most existing Video LLM pruning methods~\cite{huang2024prunevid,shen2025fastvid,sun2025adatp} follow a standard pipeline: they first \textit{uniformly} sample a fixed number of frames, encode them into a large number of visual tokens via the visual encoder, and then prune or merge these tokens to retain only a small subset~\cite{tao2024dycoke,du2026unified,wang2025metok}, which is subsequently fed into the large language model along with the text tokens from the query. Through careful analysis, we identify two key limitations in this pipeline. First, uniform frame sampling fails to select the most informative frames, as it ignores frame-level redundancy and query relevance~\cite{li2026divide,qin2026efficient,hu2025mllm}. Although adaptive frame selection has been explored in general video understanding~\cite{yu2025framevoyager,wang2025videotree,li2026maxinfo}, it has not been effectively incorporated into existing video LLM pruning approaches. We argue that frame sampling and token pruning should be jointly optimized. Second, existing methods typically concatenate visual tokens from all sampled frames and perform pruning globally, without considering frame-level importance~\cite{cao2023pumer,ye2025fitprune}. This leads to suboptimal token allocation, where highly informative frames may receive insufficient budgets while redundant frames consume excessive tokens~\cite{zhang2025flexselect,li2026keeping,ma2026contribution}.

To address these challenges, we propose \textbf{ASA-Prune}, a novel query-frame affinity-aware pruning framework based on Adaptive frame Sampling and token Allocation. To tackle the first limitation, we introduce \textbf{Query-guided Adaptive Frame Sampling (QAFS)}. Unlike conventional approaches that select a fixed number of frames, QAFS dynamically selects a variable number of frames according to the video’s information density and query relevance. It progressively selects frames until the cumulative query-frame affinity reaches a predefined threshold. To address the second limitation, we design a \textbf{Query-guided Token Budget Allocation (QTBA)} module. QTBA dynamically assigns different token budgets to each selected frame based on its affinity with the query, formulating the allocation process as a standard and elegant dynamic programming problem.

Extensive experiments across multiple benchmarks demonstrate the effectiveness of ASA-Prune. As shown in Figures~\ref{fig:flops_tradeoff} and~\ref{fig:benchmark_radar}, on LLaVA-OneVision-7B with only 10\% token retention, ASA-Prune achieves 100.6\% of the vanilla model's average accuracy while using merely 14.3\% of its FLOPs, delivering strong performance across all five evaluated benchmarks.
Our main contributions are threefold:
\begin{itemize}
    \item We identify two critical limitations in existing video LLM pruning methods: (1) reliance on uniform frame sampling, which often selects redundant or query-irrelevant frames, and (2) global token pruning that ignores frame-level importance, leading to suboptimal token allocation.
    \item We propose {ASA-Prune}, a novel training-free pruning framework that integrates {Query-guided Adaptive Frame Sampling (QAFS)} and {Query-guided Token Budget Allocation (QTBA)} modules. QAFS adaptively filters query-irrelevant and redundant frames before the visual encoder, while QTBA optimally distributes token budgets across selected frames via dynamic programming, guided by query-frame affinity.
    \item Extensive experiments on two Video LLMs across five challenging video benchmarks demonstrate that ASA-Prune achieves superior accuracy-efficiency trade-offs. It maintains or even surpasses the original model's performance at low token retention ratios while significantly reducing FLOPs and Time-To-First-Token (TTFT). Ablation studies confirm the complementary effectiveness of QAFS and QTBA under tight visual token budgets.
\end{itemize}

\begin{figure*}[t]
    \centering
    \includegraphics[width=\textwidth]{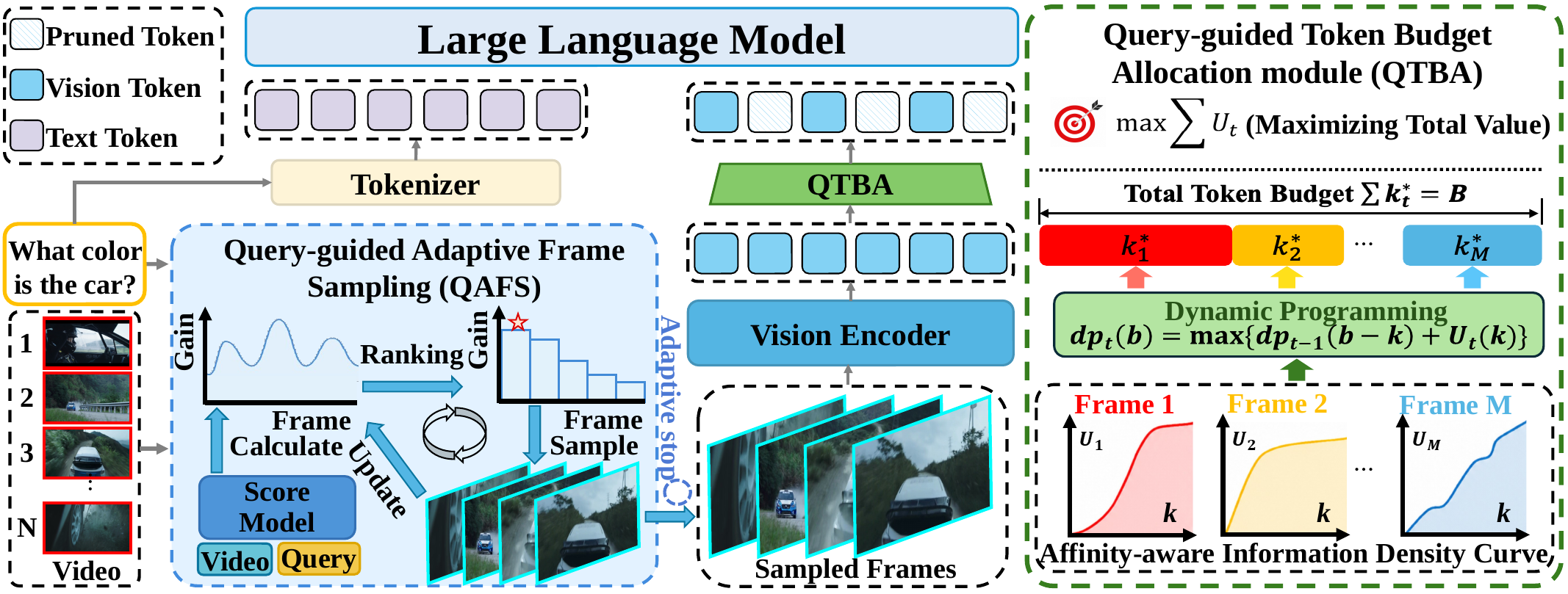}
    \caption{{Overview of ASA-Prune. Given an input video and a query, ASA-Prune first adaptively selects informative frames using the Query-guided Adaptive Frame Sampling (QAFS) module. The selected frames are then fed into the vision encoder to extract visual tokens. These tokens are subsequently passed to the Query-guided Token Budget Allocation (QTBA) module, which computes a dynamic token budget for each frame and performs per-frame token pruning accordingly.}}
    \label{fig:overview}
\end{figure*}

\section{Related Work}

\subsection{Video Large Language Models}

Video LLMs extend image-based multimodal language models to video by encoding sampled frames and projecting their visual representations into the language-model context.
Representative models have progressively advanced video understanding, with LLaVA-OneVision transferring knowledge across image, multi-image, and video tasks through a unified visual interface and LLaVA-Video further strengthening video-specific understanding and instruction following through large-scale video-centric instruction tuning~\cite{li2024llavaonevision,zhang2024llavavideo}.
Qwen2.5-VL combines dynamic-FPS sampling with absolute-time positional encoding~\cite{bai2025qwen}, and Qwen3-VL introduces explicit textual timestamps for precise temporal grounding~\cite{bai2025qwen3vl}.
However, broader temporal coverage still requires processing more frames~\cite{yao2025gens}, lengthening visual token sequences and increasing both vision encoder computation and LLM prefilling costs; this shared bottleneck motivates the inference-time compression methods discussed next~\cite{shang2025llavaprumerge,huang2025dynamicllava,xing2025conical}.

\subsection{Visual Token Compression for Video LLMs}

Visual token compression reduces inference cost by pruning~\cite{alvar2025divprune,zhang2025sparsevlm,ju2026forestprune} or merging redundant visual representations~\cite{chen2024fastv,yang2025visionzip,bolya2023token}.
Video-specific methods~\cite{hyun2025multigranular,yang2025libramerging,liu2026infomerge} such as PruneVid, HoliTom, and FlashVID further exploit spatiotemporal redundancy~\cite{huang2024prunevid,shao2025holitom,fan2026flashvid}.
However, existing pipelines typically rely on uniform frame sampling, causing redundant and query-irrelevant frames to incur unnecessary encoding costs, while global token pruning ignores frame-level importance and leads to suboptimal token allocation~\cite{li2025dytok,wang2026earlytom}.
In this paper, we propose ASA-Prune, a training-free framework that jointly performs query-guided frame selection before visual encoding and affinity-aware token budget allocation across selected frames to improve the accuracy-efficiency trade-off of Video LLMs.

\section{Method}

\subsection{Overview}

As illustrated in Figure~\ref{fig:overview}, ASA-Prune comprises two modules: Query-guided Adaptive Frame Sampling (QAFS) and Query-guided Token Budget Allocation (QTBA).
QAFS adaptively samples frames with high query-frame affinity, reducing the computation of vision encoder.
Then, QTBA computes frame-level token budget with dynamic programming using query-frame affinity. Finally, the tokens are pruned within each frame using the allocated budget.

\subsection{Query-guided Adaptive Frame Sampling}
Existing video LLM pruning methods~\cite{huang2024prunevid,shen2025fastvid,sun2025adatp} typically apply uniform frame sampling, selecting a fixed number of frames from the input video and forwarding them to the vision encoder. 
This process completely ignores query-frame affinity, i.e., the semantic relevance between the given query and each individual frame. 
As a result, many low-affinity and redundant frames are still encoded, consuming substantial computational resources while contributing little useful information for answering the query.
We therefore propose QAFS to adaptively sample high-affinity and visually novel frames.
By dynamically selecting only the most informative frames, QAFS effectively reduces unnecessary visual encoding cost while preserving both query-relevant information and adequate temporal coverage.

Given an $N$-frame video $\mathbf{V}=\{\mathbf{x}_i\}_{i=1}^{N}$ and a query $q$, we use the lightweight MobileCLIP2~\cite{faghri2025mobileclip2,radford2021learning} as a score model to obtain normalized embeddings $\mathbf{z}_i=E_v(\mathbf{x}_i)$ and $\mathbf{z}_q=E_t(q)$, where $E_v$ and $E_t$ represent vision and text encoder of MobileCLIP2. We calculate the query-frame affinity of the frame $i$ as
\begin{equation}
    a_i=\mathbf{z}_i^\top\mathbf{z}_q,
\end{equation}
where $a_i \in [0,1]$ measure the semantic relevance between the query and each frame. 

Our sampling process is as follows. At each step, we select one frame and move the selected frame index from candidate frame set to selected frame set. Formally, let $\mathcal{C}$ and $\mathcal{I}$ denote the candidate and the selected frame set, respectively. In the beginning of sampling, we have $\mathcal{C}=\{1,2,...,N\}$ and $\mathcal{I}=\emptyset$.
Sampling frames solely by query-frame affinity may favor visually similar frames and thereby reduce temporal coverage. Therefore, at $m$-th step, we compute $g_i^{(m)}$, the \textit{affinity gain} of sampling frame $i$, as follows:
\begin{equation}
    g_i^{(m)}
    =
    a_i
    \left(
    1-\max_{j\in\mathcal{I}}
    \mathrm{sim}\!\left(\mathbf{z}_i,\mathbf{z}_j\right)
    \right), i \in \mathcal{C}.
\end{equation}
The affinity term $a_i$ favors query related frames, while the second term suppresses frames that are semantic similar with the selected frames in $\mathcal{I}$. Specifically, in the first step, the second term is equal to 1 for all tokens.

At $m$-th step, we greedily select the candidate frame with highest $g_i^{(m)}$ and then move the corresponding frame index from $\mathcal{C}$ to $\mathcal{I}$.  
The sampling step will repeat for multiple times until the sampled frames in selected set $\mathcal{I}$ reaches a target fraction ($\eta$) of the total query-frame affinities:
\begin{equation}
    \label{eq:qafs-stopping}
    \sum_{i\in\mathcal{I}} a_i
    \geq \eta \sum_{i=1}^{N} a_i,
\end{equation}
where $\eta$ is a hyperparameter, controlling the required ratio of total query-frame affinities.
Let $M=|\mathcal{I}|$ denote the number of sampled frames after our adaptive sampling process. For easy explanation, we define the selected frames as $\{\hat{\mathbf{x}}_t\}_{t=1}^{M}$. 

Next, we forward the selected frames to the vision encoder to extract visual tokens. For the $t$-th selected frame, let $\mathbf{H}_t=\{\mathbf{h}_t^p\}_{p=1}^{P}$ denote its $P$ visual tokens, where $\mathbf{h}_t^p$ is the token at position $p$. Since the number of tokens is still large, we perform a temporal token merging.

Instead of merging entire frames, we compare corresponding token positions across adjacent frames. Let $s_t^p=\mathrm{sim}(\mathbf{h}_t^p,\mathbf{h}_{t+1}^p)$ denote the similarity at position $p$ between frames $t$ and $t+1$. Each maximal temporal segment $[l,r]$ whose consecutive similarities exceed $\tau$ is merged into a single mean token by
\begin{equation}
    \overline{\mathbf{h}}_a^p
    = \frac{1}{r-l+1}\sum_{t=l}^{r}\mathbf{h}_t^p,
    \qquad s_t^p>\tau,\ \forall t\in[l,r-1].
\end{equation}
Anchored at frame $l$, each merged token replaces its segment counterparts, reducing temporal redundancy while preserving time-varying content.

\subsection{Query-guided Token Budget Allocation}

After QAFS selects the informative frames and the vision encoder extracts their visual tokens, the number of tokens remains large, resulting in high computational cost. While most existing methods perform global token pruning or merging under a shared budget, they overlook frame-level importance. Consequently, highly informative frames may receive insufficient tokens, while redundant frames waste budget.
To address this, we propose the Query-guided Token Budget Allocation (QTBA) module. QTBA constructs an affinity-aware information density curve for each frame and optimally allocates the shared token budget across frames using standard dynamic programming.

Specifically, QTBA initializes the importance score of each token at position $p$ in frame $t$ using the mean attention weight $w_t^p$
 from the final layer of the vision encoder. To better incorporate query-frame affinity, we calibrate this score using the affinity change $\Delta a_t=a_{t+1}-a_t$
 and the temporal similarity $s_t^p$
 between adjacent frames:

\begin{equation}
    d_t^p = \Delta a_{t-1}\left(1-s_{t-1}^p\right)
    - \Delta a_t\left(1-s_t^p\right).
\end{equation}
At temporal boundaries, only the available neighboring term is used. The calibrated weight is then computed as:
\begin{equation}
    \label{eq:qtba-calibrated-weight}
    \widetilde{w}_t^p = w_t^p\left(1+d_t^p\right).
\end{equation}
This calibration assigns higher weights to tokens in frames with stronger query affinity and lower weights to less relevant frames. Therefore, $\widetilde{w}_t^p$ serves as a better importance criteria for the vision token at position $p$ of frame $t$.

To determine each frame's token budget, we jointly consider its absolute query-frame affinity and the information gain of keeping additional tokens.
To quantify this gain, we rank the $P_t$ remaining tokens $\mathbf{h}_t^p$ in frame $t$ by calibrated weight $\widetilde{w}_t^p$ from Eq.~\eqref{eq:qtba-calibrated-weight}. The coverage of the top $j$ tokens is
\begin{equation}
    \label{eq:qtba-coverage}
    C_t(j)=\frac{1}{P_t}\sum_{p=1}^{P_t}
    \max_{0<i\le j}
    \mathrm{sim}\!\left(\mathbf{h}_t^p,\mathbf{h}_t^i\right).
\end{equation}
We define the information gain of the $j$-th token as the increase in coverage, $c_t^j=C_t(j)-C_t(j-1)$, where $C_t(0)=0$. The information density of this token is
\begin{equation}
v_t^j=a_t \cdot \widetilde{w}_t^j \cdot c_t^j.
\end{equation}
Here, larger $v_t^j$ means the $j$-th token is more informative and smaller $v_t^j$ means this token is less informative. Next, we compute $U_t(k)=\sum_{j=1}^{k}v_t^j$ where $U_t(k)$ defines a frame-wise information density curve that estimates the cumulative information density of retaining the top $k$ tokens in frame $t$.

After constructing the information density curve $U_t$ for each frame, we formulate global budget allocation as a separable discrete resource-allocation problem. Each frame $t$ retains $k_t\in\{0,\ldots,P_t\}$ tokens. Coupled only by the shared budget $B$, the globally optimal allocation under the proposed value curves solves
\begin{equation}
    \max_{\{k_t\}} \sum_{t=1}^{M} U_t(k_t)
    \qquad \mathrm{s.t.} \sum_{t=1}^{M} k_t = B.
\end{equation}
This problem has optimal substructure: once $k$ tokens are assigned to frame $t$, the remaining $b-k$ tokens must be allocated optimally among the first $t-1$ frames. We thus define $dp_t(b)$ as the maximum cumulative value obtainable from the first $t$ frames using exactly $b$ tokens, with $dp_0(0)=0$. The dynamic state transition is
\begin{equation}
    dp_t(b)=\max_{0\leq k\leq \min(P_t,b)}
    \left\{dp_{t-1}(b-k)+U_t(k)\right\}.
\end{equation}
Backtracking from $dp_M(B)$ recovers the optimal allocation $\{k_t^\star\}_{t=1}^{M}$, with each frame $t$ retaining its top $k_t^\star$ tokens.

\begin{table*}[!t]
    \centering
    \footnotesize
    \setlength{\tabcolsep}{4.4pt}
    \begin{tabular}{lccccccccccc}
        \toprule
        \multirow{2}{*}{Method} & \multirow{2}{*}{\shortstack{Token\\Ratio $R$}} & \multirow{2}{*}{\shortstack{Total $\downarrow$\\FLOPs (T)}} & \multirow{2}{*}{\shortstack{FLOPs $\downarrow$\\Ratio (\%)}} & \multirow{2}{*}{\shortstack{TTFT $\downarrow$\\(ms)}} & VideoMME & EgoSchema & \multirow{2}{*}{\shortstack{LongVideo\\Bench $\uparrow$}} & MLVU & MVBench & \multicolumn{2}{c}{Avg. $\uparrow$} \\
        & & & & & $\uparrow$ & $\uparrow$ & & $\uparrow$ & $\uparrow$ & Score & \% \\
        \midrule
        \rowcolor{gray!15} Vanilla & 100\% & 119.8 & 100.0 & 2192.8 & 59.0 & 60.4 & 57.8 & 67.2 & 58.0 & 60.5 & 100.0 \\
        \midrule
        EarlyTom & \multirow{5}{*}{20\%} & 33.1 & 27.6 & 946.2 & 58.1 & 59.8 & 56.7 & 66.2 & 57.5 & 59.7 & 98.6 \\
        AOT & & 35.7 & 29.8 & 1205.7 & 58.5 & \textbf{60.7} & 56.3 & 65.7 & 58.0 & 59.8 & 98.9 \\
        FlashVID & & 36.8 & 30.7 & 1137.6 & 58.6 & 60.1 & \underline{57.4} & 65.5 & \underline{58.1} & 59.9 & 99.2 \\
        HoliTom & & 33.4 & 27.9 & 1170.1 & \underline{58.7} & 60.5 & 56.6 & \underline{67.0} & \textbf{58.5} & \underline{60.3} & \underline{99.6} \\
        \rowcolor{lightgreen!80} \textbf{Ours} & & \textbf{23.5} & \textbf{19.6} & \textbf{723.3} & \textbf{59.6} & \underline{60.6} & \textbf{58.1} & \textbf{67.4} & \textbf{58.5} & \textbf{60.8} & \textbf{100.6} \\
        \midrule
        EarlyTom & \multirow{5}{*}{15\%} & 29.9 & 25.0 & 857.4 & 57.4 & 60.1 & 56.3 & \underline{65.9} & 57.6 & 59.4 & 98.3 \\
        AOT & & 31.9 & 26.6 & 1076.9 & 57.7 & \textbf{61.3} & 55.7 & 64.5 & 58.0 & 59.4 & 98.3 \\
        FlashVID & & 32.9 & 27.4 & 1036.7 & 58.4 & 59.7 & \textbf{57.7} & 65.3 & 57.8 & 59.8 & 98.9 \\
        HoliTom & & 30.7 & 25.6 & 1059.7 & \underline{58.7} & \underline{61.2} & \textbf{57.7} & 65.8 & \underline{58.2} & \underline{60.3} & \underline{99.8} \\
        \rowcolor{lightgreen!80} \textbf{Ours} & & \textbf{20.4} & \textbf{17.0} & \textbf{623.2} & \textbf{59.2} & 61.1 & \underline{57.4} & \textbf{68.1} & \textbf{58.7} & \textbf{60.9} & \textbf{100.7} \\
        \midrule
        EarlyTom & \multirow{5}{*}{10\%} & 26.9 & 22.5 & 830.3 & 56.9 & 59.0 & 54.1 & 64.0 & 56.3 & 58.1 & 96.0 \\
        AOT & & 28.2 & 23.5 & 1026.6 & 57.1 & 60.7 & 54.5 & 63.2 & 57.5 & 58.6 & 96.9 \\
        FlashVID & & 29.2 & 24.3 & 996.6 & \underline{58.5} & 60.0 & \underline{56.4} & \underline{64.8} & 57.6 & 59.5 & 98.4 \\
        HoliTom & & 27.7 & 23.1 & 989.5 & 58.3 & \underline{60.8} & \underline{56.4} & \underline{64.8} & \underline{58.6} & \underline{59.8} & \underline{98.9} \\
        \rowcolor{lightgreen!80} \textbf{Ours} & & \textbf{17.1} & \textbf{14.3} & \textbf{610.7} & \textbf{59.5} & \textbf{61.0} & \textbf{57.1} & \textbf{67.7} & \textbf{58.9} & \textbf{60.8} & \textbf{100.6} \\
        \midrule
        EarlyTom & \multirow{5}{*}{5\%} & 24.0 & 20.0 & 746.9 & 52.7 & 55.9 & 50.0 & 61.0 & 52.0 & 54.3 & 89.8 \\
        AOT & & 24.7 & 20.6 & 979.8 & 55.2 & \underline{60.3} & 52.0 & 60.9 & 55.9 & 56.8 & 94.0 \\
        FlashVID & & 25.6 & 21.4 & 902.0 & \underline{56.2} & 58.6 & \underline{54.3} & \underline{62.2} & 55.9 & 57.4 & 95.0 \\
        HoliTom & & 24.8 & 20.7 & 928.8 & 56.1 & 60.2 & 53.1 & 61.7 & \textbf{57.6} & \underline{57.7} & \underline{95.5} \\
        \rowcolor{lightgreen!80} \textbf{Ours} & & \textbf{13.5} & \textbf{11.3} & \textbf{505.8} & \textbf{58.2} & \textbf{60.4} & \textbf{55.1} & \textbf{64.4} & \underline{57.1} & \textbf{59.0} & \textbf{97.6} \\
        \midrule
        EarlyTom & \multirow{5}{*}{2\%} & 22.3 & 18.6 & 738.1 & 47.6 & 50.7 & 47.5 & 56.7 & 46.0 & 49.7 & 82.1 \\
        AOT & & 22.6 & 18.9 & 897.3 & 51.7 & \underline{57.7} & 50.4 & \underline{59.2} & \underline{54.0} & \underline{54.6} & 90.3 \\
        FlashVID & & 23.4 & 19.5 & 893.1 & 51.6 & 56.3 & 50.0 & 56.9 & 51.8 & 53.3 & 88.2 \\
        HoliTom & & 23.1 & 19.3 & 882.2 & \underline{52.5} & 57.1 & \underline{51.2} & 58.7 & 53.8 & \underline{54.6} & \underline{90.4} \\
        \rowcolor{lightgreen!80} \textbf{Ours} & & \textbf{11.5} & \textbf{9.6} & \textbf{486.4} & \textbf{54.8} & \textbf{58.7} & \textbf{51.8} & \textbf{60.6} & \textbf{55.0} & \textbf{56.2} & \textbf{92.9} \\
        \bottomrule
    \end{tabular}
    \caption{Comparison with state-of-the-art token compression methods on LLaVA-OneVision-7B with 64 sampled frames. At each retention ratio, the best result in each column is shown in bold, and the second-best accuracy result is underlined.}
    \label{tab:main_onevision}
\end{table*}

\begin{table*}[t]
    \centering
    \footnotesize
    \setlength{\tabcolsep}{4.4pt}
    \begin{tabular}{lccccccccccc}
        \toprule
        \multirow{2}{*}{Method} & \multirow{2}{*}{\shortstack{Token\\Ratio $R$}} & \multirow{2}{*}{\shortstack{Total $\downarrow$\\FLOPs (T)}} & \multirow{2}{*}{\shortstack{FLOPs $\downarrow$\\Ratio (\%)}} & \multirow{2}{*}{\shortstack{TTFT $\downarrow$\\(ms)}} & VideoMME & EgoSchema & \multirow{2}{*}{\shortstack{LongVideo\\Bench $\uparrow$}} & MLVU & MVBench & \multicolumn{2}{c}{Avg. $\uparrow$} \\
        & & & & & $\uparrow$ & $\uparrow$ & & $\uparrow$ & $\uparrow$ & Score & \% \\
        \midrule
        \rowcolor{gray!15} Vanilla & 100\% & 110.7 & 100.0 & 2029.7 & 64.1 & 57.3 & 58.7 & 71.0 & 60.7 & 62.4 & 100.0 \\
        \midrule
        EarlyTom & \multirow{5}{*}{15\%} & 28.3 & 25.5 & 1132.7 & 61.4 & 54.6 & 53.3 & 65.4 & 55.9 & 58.1 & 93.2 \\
        AOT & & 30.3 & 27.4 & 1201.2 & 61.4 & 54.5 & 55.2 & 66.7 & 57.2 & 59.0 & 94.6 \\
        FlashVID & & 31.6 & 28.5 & 1218.0 & 61.0 & \textbf{54.8} & \textbf{57.1} & 66.8 & 57.3 & 59.4 & 95.4 \\
        HoliTom & & 32.0 & 28.9 & 1222.5 & \underline{61.6} & 54.6 & 56.0 & \underline{67.2} & \underline{58.2} & \underline{59.5} & \underline{95.5} \\
        \rowcolor{lightgreen!80} \textbf{Ours} & & \textbf{22.1} & \textbf{19.9} & \textbf{1042.7} & \textbf{62.4} & \underline{54.7} & \underline{56.9} & \textbf{68.0} & \textbf{58.6} & \textbf{60.1} & \textbf{96.4} \\
        \midrule
        EarlyTom & \multirow{5}{*}{10\%} & 25.8 & 23.3 & 948.7 & 59.7 & 52.2 & 52.1 & 64.9 & 54.3 & 56.6 & 90.8 \\
        AOT & & 27.2 & 24.6 & 1148.1 & 59.5 & 53.2 & 54.0 & \underline{66.9} & 56.2 & 58.0 & 92.9 \\
        FlashVID & & 28.5 & 25.8 & 1016.0 & 60.1 & \underline{53.3} & \underline{56.2} & 64.9 & 57.1 & \underline{58.3} & \underline{93.6} \\
        HoliTom & & 29.2 & 26.4 & 1012.3 & \underline{61.5} & \textbf{53.4} & 54.8 & 64.3 & \underline{57.2} & \underline{58.3} & 93.5 \\
        \rowcolor{lightgreen!80} \textbf{Ours} & & \textbf{19.1} & \textbf{17.3} & \textbf{867.8} & \textbf{62.4} & \textbf{53.4} & \textbf{56.6} & \textbf{68.4} & \textbf{58.5} & \textbf{59.8} & \textbf{95.9} \\
        \midrule
        EarlyTom & \multirow{5}{*}{5\%} & 23.5 & 21.2 & 881.3 & 55.3 & 48.9 & 49.9 & 59.0 & 50.5 & 52.7 & 84.6 \\
        AOT & & 24.2 & 21.8 & 904.4 & 57.9 & 49.1 & 50.4 & 58.2 & 54.8 & 54.1 & 86.8 \\
        FlashVID & & 25.3 & 22.9 & 915.4 & 57.8 & \textbf{52.4} & 53.6 & \underline{62.1} & 54.4 & \underline{56.1} & 90.0 \\
        HoliTom & & 26.0 & 23.5 & 934.2 & \underline{59.7} & 51.4 & \underline{53.8} & 60.2 & \underline{55.6} & \underline{56.1} & \underline{90.2} \\
        \rowcolor{lightgreen!80} \textbf{Ours} & & \textbf{15.6} & \textbf{14.1} & \textbf{614.2} & \textbf{61.4} & \underline{52.2} & \textbf{55.3} & \textbf{65.2} & \textbf{58.0} & \textbf{58.4} & \textbf{93.7} \\
        \bottomrule
    \end{tabular}
    \caption{Comparison with state-of-the-art token compression methods on LLaVA-Video-7B with 64 sampled frames. At each retention ratio, the best result in each column is shown in bold, and the second-best accuracy result is underlined.}
    \label{tab:main_llavavideo}
\end{table*}

\section{Experiments}

\subsection{Experimental Settings}

\subsubsection{Benchmarks}
We evaluate our method on five widely used video understanding benchmarks: VideoMME~\cite{fu2025videomme}, EgoSchema~\cite{mangalam2023egoschema}, LongVideoBench~\cite{wu2024longvideobench}, MLVU~\cite{zhou2025mlvu}, and MVBench~\cite{li2024mvbench}.
These benchmark tests cover different video lengths, question types, and inference requirements, comprehensively evaluating the effectiveness and generality of visual token compression in different video understanding scenarios.

\subsubsection{Compared Methods}
We compare against four recent training-free Video LLM compression methods spanning different compression stages and mechanisms: EarlyTom~\cite{wang2026earlytom} performs early vision encoder compression; AOT~\cite{li2026aot} aggregates tokens through local-global anchors and optimal transport; FlashVID~\cite{fan2026flashvid} combines attention-diversity selection with tree-based spatiotemporal merging; and HoliTom~\cite{shao2025holitom} integrates redundancy-aware partitioning with visual and inner-LLM token merging. We also include two training-free frame selection methods, Q-Frame~\cite{zhang2025qframe} and WFS-SB~\cite{chen2026wfssb}, to directly compare QAFS with specialized frame selection baselines.

\subsubsection{Inference Cost Evaluation}
We measure inference cost using total FLOPs and Time-To-First-Token (TTFT). Total FLOPs include the main vision encoder and LLM prefilling costs, as well as the cost of MobileCLIP2~\cite{faghri2025mobileclip2} frame sampling for our method. We compute the FLOPs ratio relative to the corresponding vanilla model. TTFT is measured the generation of the first output token and includes MobileCLIP2 frame sampling latency for our method.

\subsubsection{Implementation Details}
We evaluate our method on LLaVA-OneVision-7B and LLaVA-Video-7B using LMMs-Eval, with all methods sharing the same 64 uniformly sampled frames unless otherwise specified.
For $N$ frames at retention ratio $R$, the total token budget is $B=R\cdot N\cdot N_v$, where $N_v=196$ for LLaVA-OneVision-7B and $N_v=169$ for LLaVA-Video-7B.
We compute query-frame affinity with MobileCLIP2-S0 and set the temporal merging threshold to $\tau=0.8$.
For comparable encoding costs, we calibrate $\eta$ in Eq.~\eqref{eq:qafs-stopping} using only frame selection on 50 random samples per dataset, targeting a mean of 32 frames per video.

\subsection{Main Results}

\subsubsection{Results on LLaVA-OneVision-7B}

Table~\ref{tab:main_onevision} compares ASA-Prune with EarlyTom, AOT, FlashVID, and HoliTom in average accuracy, FLOPs ratio, and TTFT across five token-retention ratios.
ASA-Prune consistently achieves the highest average accuracy, the lowest FLOPs ratio, and the lowest TTFT among all compared methods.
From 20\% to 10\% retention, its average score remains stable at 60.8, 60.9, and 60.8, corresponding to 100.6\%, 100.7\%, and 100.6\% of the vanilla accuracy, while the FLOPs ratio decreases from 19.6\% to 17.0\% and 14.3\%.
The slight improvement over the vanilla model suggests that removing excessive visual-token redundancy can improve evidence utilization.
At 10\% retention, ASA-Prune reduces TTFT from 2192.8 to 610.7 ms and outperforms the strongest baseline by 1.0 average-score point.
Under tighter budgets of 5\% and 2\%, its advantage increases to 1.3 and 1.6 points, respectively, while retaining 92.9\% of the vanilla accuracy with a 9.6\% FLOPs ratio at 2\%, confirming robust performance when the available token budget is constrained.

\subsubsection{Results on LLaVA-Video-7B}

Table~\ref{tab:main_llavavideo} evaluates ASA-Prune on LLaVA-Video-7B at 15\%, 10\%, and 5\% token retention.
ASA-Prune achieves the highest average scores of 60.1, 59.8, and 58.4 with FLOPs ratios of 19.9\%, 17.3\%, and 14.1\%, respectively, while consistently attaining the lowest TTFT.
Its margin over the strongest baseline increases from 0.6 to 1.5 and 2.3 points as the budget decreases, demonstrating that its accuracy--efficiency advantage transfers across Video LLM backbones and becomes more pronounced under aggressive compression.

\begin{table}[!t]
    \centering
    \footnotesize
    \setlength{\tabcolsep}{1pt}
    \begin{tabular*}{\columnwidth}{@{\extracolsep{\fill}}lccccc@{}}
        \toprule
        \multirow[c]{2}{*}{Method} & \multirow[c]{2}{*}{QAFS} & Vision & Visual Token & LLM & Total TTFT \\
        & & Encoder & Processing & Prefill & $\downarrow$ \\
        \midrule
        Vanilla & -- & 714.2 & 78.2 & 1400.5 & 2192.8 \\
        \midrule
        EarlyTom & -- & \underline{624.0} & \textbf{64.9} & \textbf{141.4} & \underline{830.3} \\
        AOT & -- & 747.8 & 133.9 & 145.0 & 1026.6 \\
        FlashVID & -- & 715.8 & 136.4 & \underline{144.4} & 996.6 \\
        HoliTom & -- & 704.2 & 137.6 & 147.7 & 989.5 \\
        \textbf{ASA-Prune} & 39.8 & \textbf{353.3} & \underline{72.9} & 144.8 & \textbf{610.7} \\
        \bottomrule
    \end{tabular*}
    \caption{TTFT breakdown on LLaVA-OneVision-7B with 64 sampled frames. Compression methods retain 10\% of visual tokens, and latency is reported in milliseconds. Best and second-best results are bold and underlined.}
    \label{tab:ttft_breakdown}
\end{table}

\begin{figure}[t]
    \centering
    \includegraphics[width=\columnwidth]{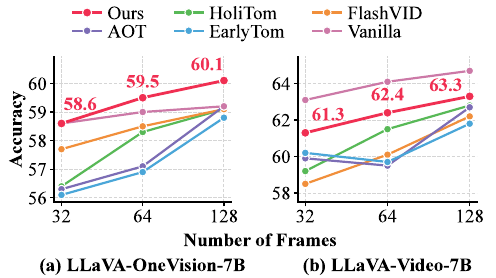}
    \caption{VideoMME accuracy versus sampled frames on two Video LLMs at 10\% visual token retention. }
    \label{fig:frames_scaling}
\end{figure}

\subsection{Efficiency Study}

Table~\ref{tab:ttft_breakdown} reports TTFT with 64 frames at 10\% visual token retention.
ASA-Prune's 39.8 ms QAFS latency includes MobileCLIP2-based frame selection.
With equal token retention, all methods have similar LLM prefill latency, so their TTFT differences arise mainly from vision encoding and token processing.
AOT, FlashVID, and HoliTom compress tokens after the vision encoder, leaving encoder latency near the vanilla model's 714.2 ms.
EarlyTom reduces latency to 624.0 ms by compressing within the encoder, but all frames still enter it and incur computation before compression.
Instead, QAFS filters redundant and query-irrelevant frames before the vision encoder.
Despite its 39.8 ms overhead, QAFS reduces vision encoder latency to 353.3 ms.
Together, QAFS and visual encoding take 393.1 ms, 37.0\% less than EarlyTom's vision encoder alone.
Consequently, ASA-Prune reduces TTFT from 2192.8 to 610.7 ms, corresponding to a $3.6\times$ speedup over vanilla inference and  demonstrating that pre-encoding frame selection effectively reduces the otherwise substantial visual encoding overhead.

\subsection{Scaling with the Number of Sampled Frames}

Increasing the number of sampled frames expands temporal coverage while also introducing more redundant content. Figure~\ref{fig:frames_scaling} evaluates this scaling behavior at 10\% visual token retention. As the number of frames increases from 32 to 128, ASA-Prune improves from 58.6 to 60.1 on LLaVA-OneVision-7B and from 61.3 to 63.3 on LLaVA-Video-7B, consistently outperforming all compression baselines. On LLaVA-OneVision-7B, it matches vanilla performance at 32 frames and surpasses it by 0.5 and 0.9 points at 64 and 128 frames, respectively. On LLaVA-Video-7B, the gap to vanilla narrows from 1.8 points at 32 frames to 1.4 points at 128 frames. These results show that ASA-Prune benefits from a larger candidate frame pool despite the fixed 10\% retention ratio, suggesting that QAFS exploits broader temporal coverage to select complementary evidence from diverse video moments, while QTBA concentrates the retained budget on the most informative frame for downstream reasoning.

\subsection{Ablation and Transfer Analysis}

\begin{table}[!t]
    \centering
    \footnotesize
    \setlength{\tabcolsep}{2.2pt}
    \renewcommand{\arraystretch}{1.08}
    \begin{tabular*}{\columnwidth}{@{\extracolsep{\fill}}lccccc@{}}
        \toprule
        Variant & 5\% & 10\% & 15\% & 20\% & Avg. \\
        \midrule
        No Selection & \underline{57.5} & 58.2 & \underline{59.0} & \underline{59.5} & 58.6 \\
        Q-Frame & 56.9 & 57.9 & 57.9 & 58.5 & 57.8 \\
        WFS-SB & 57.2 & \underline{59.0} & \textbf{59.2} & 59.3 & \underline{58.7} \\
        \midrule
        \textbf{ASA-Prune (QAFS)} & \textbf{58.2} & \textbf{59.5} & \textbf{59.2} & \textbf{59.6} & \textbf{59.1} \\
        \bottomrule
    \end{tabular*}
    \caption{Ablation of QAFS on VideoMME. Accuracy (\%) with LLaVA-OneVision-7B. QTBA is kept fixed. Best and second-best results are bold and underlined.}
    \label{tab:ablation_QAFS}
\end{table}

\begin{table}[!t]
    \centering
    \footnotesize
    \setlength{\tabcolsep}{2.2pt}
    \renewcommand{\arraystretch}{1.08}
    \begin{tabular*}{\columnwidth}{@{\extracolsep{\fill}}lccccc@{}}
        \toprule
        Variant & 5\% & 10\% & 15\% & 20\% & Avg. \\
        \midrule
        Uniform & 57.7 & 58.3 & \textbf{59.3} & 59.2 & 58.6 \\
        Greedy & 57.9 & 58.5 & 58.8 & \underline{59.4} & \underline{58.7} \\
        Query-Relevance & \underline{58.0} & \underline{59.0} & 58.6 & 59.3 & \underline{58.7} \\
        \midrule
        \textbf{ASA-Prune (QTBA)} & \textbf{58.2} & \textbf{59.5} & \underline{59.2} & \textbf{59.6} & \textbf{59.1} \\
        \bottomrule
    \end{tabular*}
    \caption{Ablation of QTBA on VideoMME. Accuracy (\%) with LLaVA-OneVision-7B. QAFS is kept fixed. Best and second-best results are bold  and underlined.}
    \label{tab:ablation_QTBA}
\end{table}

\subsubsection{Effects of QAFS}

To isolate QAFS, we fix QTBA and the global visual token budget and use the same pool of 64 frames shown in Table~\ref{tab:ablation_QAFS}. No Selection uses all 64 frames, Q-Frame and WFS-SB each select 32 frames, while QAFS dynamically selects about 32 frames on average for each video-query pair. Compared with No Selection, QAFS increases the mean VideoMME accuracy across the four retention ratios from 58.6\% to 59.1\%. Its gains reach 0.7 and 1.3 points at 5\% and 10\% retention, compared with 0.2 and 0.1 points at 15\% and 20\%, showing that filtering irrelevant and redundant frames better preserves the limited token budget under aggressive compression. Under a comparable average frame budget, QAFS also outperforms Q-Frame and WFS-SB by 1.3 and 0.4 average-score points, respectively. Unlike fixed-count selection, QAFS admits fewer frames when relevant evidence is concentrated and more when it is dispersed, thereby adapting temporal coverage to each video-query pair.

\subsubsection{Effects of QTBA}

To isolate QTBA, we fix QAFS and compare it with three alternatives under the same global token budget shown in Table~\ref{tab:ablation_QTBA}. Uniform allocation assigns equal tokens while ignoring inter-frame differences. Greedy allocation follows immediate marginal gains without evaluating complete allocation combinations. Query-relevance based allocation considers frame relevance but ignores intra-frame redundancy and diminishing token gains. QTBA instead jointly optimizes frame-wise token counts using dynamic programming. Across four retention ratios, QTBA averages 59.1\% on VideoMME, exceeding uniform allocation by 0.5 points and both alternatives by 0.4 points. It maintains consistently strong performance, achieving the best results at 5\%, 10\%, and 20\% retention and remaining within 0.1 points of the best result at 15\%. This stability supports globally coordinated token allocation that accounts for frame relevance, redundancy, and marginal token value.

\subsubsection{Transferability of QAFS}

We integrate QAFS into FlashVID and HoliTom while preserving their compression strategies under the same 64-frame candidate pool and global visual token budget. As shown in Table~\ref{tab:frame_transfer}, QAFS raises the three-benchmark average of FlashVID from 59.9 to 61.0 at 10\% retention and from 57.6 to 58.7 at 5\%, yielding a consistent 1.1-point gain. For HoliTom, the average increases from 59.8 to 60.3 and from 57.0 to 58.0, with the gain expanding from 0.5 to 1.0 points as the budget tightens. Thus, QAFS consistently improves the aggregate performance of both compressors despite variations across individual benchmarks. ASA-Prune further achieves averages of 61.4 and 59.2, outperforming FlashVID+QAFS, the strongest QAFS-enhanced baseline, by 0.4 and 0.5 points, respectively. Together with the QTBA ablation, these margins show that global token allocation provides additional benefits beyond query-guided frame selection.

\begin{table}[!t]
    \centering
    \footnotesize
    \setlength{\tabcolsep}{1.5pt}
    \begin{tabular*}{\columnwidth}{@{\extracolsep{\fill}}lccccc@{}}
        \toprule
        \multirow{2}{*}{Method} & \multirow{2}{*}{\shortstack{Token\\Ratio $R$}} & VideoMME & \multirow{2}{*}{\shortstack{LongVideo\\Bench $\uparrow$}} & MLVU & \multirow{2}{*}{Avg. $\uparrow$} \\
        & & $\uparrow$ & & $\uparrow$ & \\
        \midrule
        Vanilla & 100\% & 59.0 & 57.8 & 67.2 & 61.3 \\
        \midrule
        FlashVID & \multirow{5}{*}{10\%} & 58.5 & 56.4 & 64.8 & 59.9 \\
        \quad +QAFS & & 59.2 & \textbf{57.4} & 66.3 & 61.0 (+1.1) \\
        HoliTom & & 58.3 & 56.4 & 64.8 & 59.8 \\
        \quad +QAFS & & 58.8 & 55.8 & 66.3 & 60.3 (+0.5) \\
        \textbf{Ours} & & \textbf{59.5} & 57.1 & \textbf{67.7} & \textbf{61.4} \\
        \midrule
        FlashVID & \multirow{5}{*}{5\%} & 56.2 & 54.3 & 62.2 & 57.6 \\
        \quad +QAFS & & 57.7 & 54.7 & 63.7 & 58.7 (+1.1) \\
        HoliTom & & 56.1 & 53.1 & 61.7 & 57.0 \\
        \quad +QAFS & & 58.1 & 52.5 & 63.4 & 58.0 (+1.0) \\
        \textbf{Ours} & & \textbf{58.2} & \textbf{55.1} & \textbf{64.4} & \textbf{59.2} \\
        \bottomrule
    \end{tabular*}
    \caption{QAFS transferability on LLaVA-OneVision-7B. ``+QAFS'' uses QAFS-selected frames with the original token compressor. Avg. denotes the mean over three benchmarks, and parenthetical values indicate gains over the corresponding baseline. Best results are shown in bold.}
    \label{tab:frame_transfer}
\end{table}

\section{Conclusion}

We introduced ASA-Prune, a training-free framework that addresses two coupled challenges in efficient Video LLM inference. QAFS dynamically selects informative frames until cumulative query-frame affinity reaches a predefined threshold, while QTBA uses dynamic programming to allocate frame-specific token budgets according to query-frame affinity. Across two Video LLMs and five benchmarks, ASA-Prune achieves the highest average accuracy and lowest total FLOPs among the compared methods at every retention ratio. On LLaVA-OneVision-7B, it preserves 100.6\% of the vanilla accuracy at 10\% token retention with only 14.3\% of its FLOPs and a $3.6\times$ TTFT speedup. Experiments on LLaVA-Video-7B and module ablations further confirm its transferability and the complementary benefits of QAFS and QTBA, especially under constrained visual token budgets. These results establish ASA-Prune as a practical approach for accelerating Video LLM inference while maintaining a strong accuracy--efficiency trade-off.

\section{Acknowledgments}
This work is supported in part by the Fundamental Research Funds for the Central Universities (Nankai University, No. 070-63263249), and in part by the Natural Science Foundation of China (No. 62676206). The computational resources are supported by the Supercomputing Center of Nankai University (NKSC).

\bibliography{aaai2027}

@inproceedings{huang2024prunevid,
  title     = {{PruneVid}: Visual Token Pruning for Efficient Video Large Language Models},
  author    = {Huang, Xiaohu and Zhou, Hao and Han, Kai},
  booktitle = {ACL Findings},
  year      = {2025},
  doi       = {10.18653/v1/2025.findings-acl.1024},
  url       = {https://aclanthology.org/2025.findings-acl.1024/}
}

@inproceedings{shao2025holitom,
  title     = {{HoliTom}: Holistic Token Merging for Fast Video Large Language Models},
  author    = {Shao, Kele and Tao, Keda and Qin, Can and You, Haoxuan and Sui, Yang and Wang, Huan},
  booktitle = {NeurIPS},
  year      = {2025},
  url       = {https://arxiv.org/abs/2505.21334}
}

@inproceedings{fan2026flashvid,
  title     = {{FlashVID}: Efficient Video Large Language Models via Training-free Tree-based Spatiotemporal Token Merging},
  author    = {Fan, Ziyang and Chen, Keyu and Xing, Ruilong and Li, Yulin and Jiang, Li and Tian, Zhuotao},
  booktitle = {ICLR},
  year      = {2026},
  url       = {https://openreview.net/forum?id=H6rDX4w6Al}
}

@inproceedings{chen2026wfssb,
  title     = {Wavelet-based Frame Selection by Detecting Semantic Boundary for Long Video Understanding},
  author    = {Chen, Wang and Zeng, Yuhui and Luo, Yongdong and Xie, Tianyu and Lin, Luojun and Ji, Jiayi and Zhang, Yan and Zheng, Xiawu},
  booktitle = {CVPR},
  month     = {June},
  year      = {2026},
  url       = {https://openaccess.thecvf.com/content/CVPR2026/html/Chen_Wavelet-based_Frame_Selection_by_Detecting_Semantic_Boundary_for_Long_Video_CVPR_2026_paper.html}
}

@inproceedings{zhang2025qframe,
  title     = {{Q-Frame}: Query-aware Frame Selection and Multi-Resolution Adaptation for Video-LLMs},
  author    = {Zhang, Shaojie and Yang, Jiahui and Yin, Jianqin and Luo, Zhenbo and Luan, Jian},
  booktitle = {ICCV},
  month     = {October},
  year      = {2025},
  url       = {https://openaccess.thecvf.com/content/ICCV2025/html/Zhang_Q-Frame_Query-aware_Frame_Selection_and_Multi-Resolution_Adaptation_for_Video-LLMs_ICCV_2025_paper.html}
}

@inproceedings{li2026divide,
  title     = {Divide, then Ground: Adapting Frame Selection to Query Types for Long-Form Video Understanding},
  author    = {Li, Jialuo and Li, Bin and Li, Jiahao and Lu, Yan},
  booktitle = {CVPR},
  year      = {2026},
  url       = {https://arxiv.org/abs/2512.04000}
}

@article{li2024llavaonevision,
  title   = {{LLaVA-OneVision}: Easy Visual Task Transfer},
  author  = {Li, Bo and Zhang, Yuanhan and Guo, Dong and Zhang, Renrui and Li, Feng and Zhang, Hao and Zhang, Kaichen and Zhang, Peiyuan and Li, Yanwei and Liu, Ziwei and Li, Chunyuan},
  journal = {TMLR},
  year    = {2025},
  url     = {https://openreview.net/forum?id=zKv8qULV6n}
}

@article{zhang2024llavavideo,
  title   = {{LLaVA-Video}: Video Instruction Tuning With Synthetic Data},
  author  = {Zhang, Yuanhan and Wu, Jinming and Li, Wei and Li, Bo and Ma, Zejun and Liu, Ziwei and Li, Chunyuan},
  journal = {TMLR},
  year    = {2025},
  url     = {https://openreview.net/forum?id=EElFGvt39K}
}

@article{bai2025qwen,
  title   = {{Qwen2.5-VL} Technical Report},
  author  = {Bai, Shuai and Chen, Keqin and Liu, Xuejing and Wang, Jialin and Ge, Wenbin and Song, Sibo and Dang, Kai and Wang, Peng and Wang, Shijie and Tang, Jun and others},
  journal = {arXiv preprint arXiv:2502.13923},
  year    = {2025},
  url     = {https://arxiv.org/abs/2502.13923}
}

@article{bai2025qwen3vl,
  title   = {{Qwen3-VL} Technical Report},
  author  = {Bai, Shuai and Cai, Yuxuan and Chen, Ruizhe and Chen, Keqin and Chen, Xionghui and Cheng, Zesen and Deng, Lianghao and Ding, Wei and Gao, Chang and Ge, Chunjiang and others},
  journal = {arXiv preprint arXiv:2511.21631},
  year    = {2025},
  url     = {https://arxiv.org/abs/2511.21631}
}

@inproceedings{lin2024videollava,
  title     = {{Video-LLaVA}: Learning United Visual Representation by Alignment Before Projection},
  author    = {Lin, Bin and Ye, Yang and Zhu, Bin and Cui, Jiaxi and Ning, Munan and Jin, Peng and Yuan, Li},
  booktitle = {EMNLP},
  year      = {2024}
}

@inproceedings{li2024llamavid,
  title     = {{LLaMA-VID}: An Image is Worth 2 Tokens in Large Language Models},
  author    = {Li, Yanwei and Wang, Chengyao and Jia, Jiaya},
  booktitle = {ECCV},
  year      = {2024}
}

@inproceedings{chen2024fastv,
  title     = {An Image is Worth 1/2 Tokens After Layer 2: Plug-and-Play Inference Acceleration for Large Vision-Language Models},
  author    = {Chen, Liang and Zhao, Haozhe and Liu, Tianyu and Bai, Shuai and Lin, Junyang and Zhou, Chang and Chang, Baobao},
  booktitle = {ECCV},
  year      = {2024}
}

@inproceedings{yang2025visionzip,
  title     = {{VisionZip}: Longer is Better but Not Necessary in Vision Language Models},
  author    = {Yang, Senqiao and Chen, Yukang and Tian, Zhuotao and Wang, Chengyao and Li, Jingyao and Yu, Bei and Jia, Jiaya},
  booktitle = {CVPR},
  year      = {2025}
}

@inproceedings{radford2021learning,
  title     = {Learning Transferable Visual Models From Natural Language Supervision},
  author    = {Radford, Alec and Kim, Jong Wook and Hallacy, Chris and Ramesh, Aditya and Goh, Gabriel and Agarwal, Sandhini and Sastry, Girish and Askell, Amanda and Mishkin, Pamela and Clark, Jack and Krueger, Gretchen and Sutskever, Ilya},
  booktitle = {ICML},
  year      = {2021}
}

@article{faghri2025mobileclip2,
  title   = {Mobile{CLIP}2: Improving Multi-Modal Reinforced Training},
  author  = {Faghri, Fartash and Anasosalu Vasu, Pavan Kumar and Koc, Cem and Shankar, Vaishaal and Toshev, Alexander T. and Tuzel, Oncel and Pouransari, Hadi},
  journal = {TMLR},
  year    = {2025},
  url     = {https://openreview.net/forum?id=WeF9zolng8},
  note    = {Featured Certification}
}

@inproceedings{song2024moviechat,
  title     = {{MovieChat}: From Dense Token to Sparse Memory for Long Video Understanding},
  author    = {Song, Enxin and Chai, Wenhao and Wang, Guanhong and Zhang, Yucheng and Zhou, Haoyang and Wu, Feiyang and Chi, Haozhe and Guo, Xun and Ye, Tian and Zhang, Yanting and others},
  booktitle = {CVPR},
  year      = {2024},
  url       = {https://arxiv.org/abs/2307.16449}
}

@inproceedings{shen2024longvu,
  title     = {{LongVU}: Spatiotemporal Adaptive Compression for Long Video-Language Understanding},
  author    = {Shen, Xiaoqian and Xiong, Yunyang and Zhao, Changsheng and Wu, Lemeng and Chen, Jun and Zhu, Chenchen and Liu, Zechun and Xiao, Fanyi and Varadarajan, Balakrishnan and Bordes, Florian and others},
  booktitle = {ICML},
  year      = {2025},
  url       = {https://proceedings.mlr.press/v267/shen25j.html}
}

@inproceedings{yu2025framevoyager,
  title     = {{Frame-Voyager}: Learning to Query Frames for Video Large Language Models},
  author    = {Yu, Sicheng and Jin, Chengkai and Wang, Huanyu and Chen, Zhenghao and Jin, Sheng and Zuo, Zhongrong and Xu, Xiaolei and Sun, Zhenbang and Zhang, Bingni and Wu, Jiawei and others},
  booktitle = {ICLR},
  year      = {2025},
  url       = {https://arxiv.org/abs/2410.03226}
}

@inproceedings{wang2025videotree,
  title     = {{VideoTree}: Adaptive Tree-based Video Representation for {LLM} Reasoning on Long Videos},
  author    = {Wang, Ziyang and Yu, Shoubin and Stengel-Eskin, Elias and Yoon, Jaehong and Cheng, Feng and Bertasius, Gedas and Bansal, Mohit},
  booktitle = {CVPR},
  year      = {2025},
  url       = {https://arxiv.org/abs/2405.19209}
}

@inproceedings{qin2026efficient,
  title     = {Efficient Frame Selection for Long Video Understanding via Reinforcement Learning},
  author    = {Qin, Yaxuan and Li, Hefei and Mu, Wenqi and He, Yancheng},
  booktitle = {CVPR},
  year      = {2026},
  url       = {https://openaccess.thecvf.com/content/CVPR2026/html/Qin_Efficient_Frame_Selection_for_Long_Video_Understanding_via_Reinforcement_Learning_CVPR_2026_paper.html}
}

@inproceedings{bolya2023token,
  title     = {Token Merging: Your {ViT} But Faster},
  author    = {Bolya, Daniel and Fu, Cheng-Yang and Dai, Xiaoliang and Zhang, Peizhao and Feichtenhofer, Christoph and Hoffman, Judy},
  booktitle = {ICLR},
  year      = {2023},
  url       = {https://arxiv.org/abs/2210.09461}
}

@inproceedings{cao2023pumer,
  title     = {{PuMer}: Pruning and Merging Tokens for Efficient Vision Language Models},
  author    = {Cao, Qingqing and Paranjape, Bhargavi and Hajishirzi, Hannaneh},
  booktitle = {ACL},
  year      = {2023},
  doi       = {10.18653/v1/2023.acl-long.721},
  url       = {https://aclanthology.org/2023.acl-long.721/}
}

@inproceedings{ye2025fitprune,
  title     = {Fit and Prune: Fast and Training-free Visual Token Pruning for Multi-modal Large Language Models},
  author    = {Ye, Weihao and Wu, Qiong and Lin, Wenhao and Zhou, Yiyi},
  booktitle = {AAAI},
  year      = {2025},
  doi       = {10.1609/aaai.v39i21.34366},
  url       = {https://ojs.aaai.org/index.php/AAAI/article/view/34366}
}

@inproceedings{huang2025dynamicllava,
  title     = {{Dynamic-LLaVA}: Efficient Multimodal Large Language Models via Dynamic Vision-language Context Sparsification},
  author    = {Huang, Wenxuan and Zhai, Zijie and Shen, Yunhang and Cao, Shaosheng and Zhao, Fei and Xu, Xiangfeng and Ye, Zheyu and Lin, Shaohui},
  booktitle = {ICLR},
  year      = {2025},
  url       = {https://openreview.net/forum?id=hzVpZDrW73}
}

@inproceedings{xing2025conical,
  title     = {Conical Visual Concentration for Efficient Large Vision-Language Models},
  author    = {Xing, Long and Huang, Qidong and Dong, Xiaoyi and Lu, Jiajie and Zhang, Pan and Zang, Yuhang and Cao, Yuhang and He, Conghui and Wang, Jiaqi and Wu, Feng and Lin, Dahua},
  booktitle = {CVPR},
  year      = {2025},
  url       = {https://openaccess.thecvf.com/content/CVPR2025/html/Xing_Conical_Visual_Concentration_for_Efficient_Large_Vision-Language_Models_CVPR_2025_paper.html}
}

@inproceedings{shang2025llavaprumerge,
  title     = {{LLaVA-PruMerge}: Adaptive Token Reduction for Efficient Large Multimodal Models},
  author    = {Shang, Yuzhang and Cai, Mu and Xu, Bingxin and Lee, Yong Jae and Yan, Yan},
  booktitle = {ICCV},
  year      = {2025},
  url       = {https://arxiv.org/abs/2403.15388}
}

@inproceedings{shen2025fastvid,
  title     = {{FastVID}: Dynamic Density Pruning for Fast Video Large Language Models},
  author    = {Shen, Leqi and Gong, Guoqiang and He, Tao and Zhang, Yifeng and Liu, Pengzhang and Zhao, Sicheng and Ding, Guiguang},
  booktitle = {NeurIPS},
  year      = {2025},
  url       = {https://arxiv.org/abs/2503.11187}
}

@inproceedings{hyun2025multigranular,
  title     = {Multi-Granular Spatio-Temporal Token Merging for Training-Free Acceleration of Video {LLMs}},
  author    = {Hyun, Jeongseok and Hwang, Sukjun and Han, Su Ho and Kim, Taeoh and Lee, Inwoong and Wee, Dongyoon and Lee, Joon-Young and Kim, Seon Joo and Shim, Minho},
  booktitle = {ICCV},
  year      = {2025},
  doi       = {10.1109/ICCV51701.2025.02224},
  url       = {https://arxiv.org/abs/2507.07990}
}

@inproceedings{sun2025adatp,
  title     = {{AdaTP}: Attention-Debiased Token Pruning for Video Large Language Models},
  author    = {Sun, Fengyuan and Shen, Leqi and Chen, Hui and Zhao, Sicheng and Han, Jungong and Ding, Guiguang},
  booktitle = {EMNLP Findings},
  year      = {2025},
  doi       = {10.18653/v1/2025.findings-emnlp.174},
  url       = {https://aclanthology.org/2025.findings-emnlp.174/}
}

@inproceedings{tao2024dycoke,
  title     = {{DyCoke}: Dynamic Compression of Tokens for Fast Video Large Language Models},
  author    = {Tao, Keda and Qin, Can and You, Haoxuan and Sui, Yang and Wang, Huan},
  booktitle = {CVPR},
  year      = {2025},
  url       = {https://openaccess.thecvf.com/content/CVPR2025/html/Tao_DyCoke_Dynamic_Compression_of_Tokens_for_Fast_Video_Large_Language_CVPR_2025_paper.html}
}

@inproceedings{zhang2025flexselect,
  title     = {{FlexSelect}: Flexible Token Selection for Efficient Long Video Understanding},
  author    = {Zhang, Yunzhu and Lu, Yu and Wang, Tianyi and Rao, Fengyun and Yang, Yi and Zhu, Linchao},
  booktitle = {NeurIPS},
  year      = {2025},
  url       = {https://openreview.net/forum?id=0D3ja9s17M}
}

@inproceedings{du2026unified,
  title     = {Unified Spatiotemporal Token Compression for Video-LLMs at Ultra-Low Retention},
  author    = {Du, Junhao and Xue, Jialong and Li, Anqi and Dai, Jincheng and Lu, Guo},
  booktitle = {CVPR},
  year      = {2026},
  url       = {https://arxiv.org/abs/2603.21957}
}

@article{li2026keeping,
  title   = {Keeping the Evidence Chain: Semantic Evidence Allocation for Training-Free Token Pruning in Video Temporal Grounding},
  author  = {Li, Jiaqi and Zheng, Shuntian and Shen, Yixian and Huang, Jia-Hong and Lu, Xiaoman and Ni, Minzhe and Guan, Yu},
  journal = {arXiv preprint arXiv:2603.05663},
  year    = {2026},
  url     = {https://arxiv.org/abs/2603.05663}
}

@inproceedings{ma2026contribution,
  title     = {Contribution-aware Token Compression for Efficient Video Understanding via Reinforcement Learning},
  author    = {Ma, Yinchao and Zhou, Qiang and Wang, Zhibin and Chen, Xianing and Yang, Hanqing and Song, Jun and Zheng, Bo},
  booktitle = {AAAI},
  year      = {2026},
  url       = {https://arxiv.org/abs/2602.01649}
}

@inproceedings{li2025f16,
  title     = {Improving {LLM} Video Understanding with 16 Frames Per Second},
  author    = {Li, Yixuan and Tang, Changli and Zhuang, Jimin and Yang, Yudong and Sun, Guangzhi and Li, Wei and Ma, Zejun and Zhang, Chao},
  booktitle = {ICML},
  year      = {2025},
  url       = {https://proceedings.mlr.press/v267/li25cg.html}
}

@inproceedings{wang2026earlytom,
  title     = {EarlyTom: Early Token Compression Completes Fast Video Understanding},
  author    = {Wang, Hesong and Jin, Xin and Lu, Lu and Li, Chenhaowen and Chen, Jian and Liu, Qiang and Wang, Huan},
  booktitle = {CVPR},
  year      = {2026},
  url       = {https://arxiv.org/abs/2605.30010}
}

@article{kim2026liteframe,
  title   = {LiteFrame: Efficient Vision Encoders Unlock Frame Scaling in Video {LLMs}},
  author  = {Kim, Jihwan and Parthasarathy, Nikhil and Qin, Danfeng and Hur, Junhwa and Sun, Deqing and Han, Bohyung and Yang, Ming-Hsuan and Gong, Boqing},
  journal = {arXiv preprint arXiv:2605.17260},
  year    = {2026},
  url     = {https://arxiv.org/abs/2605.17260}
}

@inproceedings{wang2025metok,
  title     = {{METok}: Multi-Stage Event-based Token Compression for Efficient Long Video Understanding},
  author    = {Wang, Mengyue and Chen, Shuo and Kersting, Kristian and Tresp, Volker and Ma, Yunpu},
  booktitle = {EMNLP},
  year      = {2025},
  url       = {https://arxiv.org/abs/2506.02850}
}

@article{liu2026infomerge,
  title   = {{InfoMerge}: Information-aware Token Compression for Efficient Video Large Language Models},
  author  = {Liu, Xinxin and Gan, Shiwei and Liu, Xiao and Yin, Yafeng and Xie, Lei and Lu, Sanglu},
  journal = {arXiv preprint arXiv:2606.02161},
  year    = {2026},
  url     = {https://arxiv.org/abs/2606.02161}
}

@inproceedings{li2025dytok,
  title     = {Less Is More, but Where? Dynamic Token Compression via {LLM}-Guided Keyframe Prior},
  author    = {Li, Yulin and Gui, Haokun and Fan, Ziyang and Wang, Junjie and Kang, Bin and Chen, Bin and Tian, Zhuotao},
  booktitle = {NeurIPS},
  year      = {2025},
  url       = {https://proceedings.neurips.cc/paper_files/paper/2025/hash/e618beb9449d00eb87496f25ad404e46-Abstract-Conference.html}
}

@inproceedings{hu2025mllm,
  title     = {{M-LLM} Based Video Frame Selection for Efficient Video Understanding},
  author    = {Hu, Kai and Gao, Feng and Nie, Xiaohan and Zhou, Peng and Tran, Son and Neiman, Tal and Wang, Lingyun and Shah, Mubarak and Hamid, Raffay and Yin, Bing and others},
  booktitle = {CVPR},
  year      = {2025},
  url       = {https://openaccess.thecvf.com/content/CVPR2025/html/Hu_M-LLM_Based_Video_Frame_Selection_for_Efficient_Video_Understanding_CVPR_2025_paper.html}
}

@inproceedings{yao2025gens,
  title     = {Generative Frame Sampler for Long Video Understanding},
  author    = {Yao, Linli and Wu, Haoning and Ouyang, Kun and Zhang, Yuanxing and Xiong, Caiming and Chen, Bei and Sun, Xu and Li, Junnan},
  booktitle = {ACL Findings},
  year      = {2025},
  url       = {https://aclanthology.org/2025.findings-acl.921/}
}

@inproceedings{li2026maxinfo,
  title     = {{MaxInfo}: A Training-Free Key-Frame Selection Method Using Maximum Volume for Enhanced Video Understanding},
  author    = {Li, Pengyi and Abdullaeva, Irina and Gambashidze, Alexander and Kuznetsov, Andrey and Oseledets, Ivan},
  booktitle = {WACV},
  year      = {2026},
  url       = {https://openaccess.thecvf.com/content/WACV2026/html/Li_MaxInfo_A_Training-Free_Key-Frame_Selection_Method_Using_Maximum_Volume_for_WACV_2026_paper.html}
}

@inproceedings{zhang2023videollama,
  title     = {Video-{LL}a{MA}: An Instruction-tuned Audio-Visual Language Model for Video Understanding},
  author    = {Zhang, Hang and Li, Xin and Bing, Lidong},
  booktitle = {EMNLP System Demonstrations},
  year      = {2023},
  doi       = {10.18653/v1/2023.emnlp-demo.49},
  url       = {https://aclanthology.org/2023.emnlp-demo.49/}
}

@inproceedings{maaz2024videochatgpt,
  title     = {Video-{C}hat{GPT}: Towards Detailed Video Understanding via Large Vision and Language Models},
  author    = {Maaz, Muhammad and Rasheed, Hanoona and Khan, Salman and Khan, Fahad},
  booktitle = {ACL},
  year      = {2024},
  doi       = {10.18653/v1/2024.acl-long.679},
  url       = {https://aclanthology.org/2024.acl-long.679/}
}

@inproceedings{jin2024chatunivi,
  title     = {Chat-{U}ni{V}i: Unified Visual Representation Empowers Large Language Models with Image and Video Understanding},
  author    = {Jin, Peng and Takanobu, Ryuichi and Zhang, Wancai and Cao, Xiaochun and Yuan, Li},
  booktitle = {CVPR},
  year      = {2024},
  url       = {https://openaccess.thecvf.com/content/CVPR2024/html/Jin_Chat-UniVi_Unified_Visual_Representation_Empowers_Large_Language_Models_with_Image_CVPR_2024_paper.html}
}

@inproceedings{alvar2025divprune,
  title     = {{DivPrune}: Diversity-based Visual Token Pruning for Large Multimodal Models},
  author    = {Alvar, Saeed Ranjbar and Singh, Gursimran and Akbari, Mohammad and Zhang, Yong},
  booktitle = {CVPR},
  year      = {2025},
  url       = {https://openaccess.thecvf.com/content/CVPR2025/html/Alvar_DivPrune_Diversity-based_Visual_Token_Pruning_for_Large_Multimodal_Models_CVPR_2025_paper.html}
}

@inproceedings{zhang2025sparsevlm,
  title     = {{SparseVLM}: Visual Token Sparsification for Efficient Vision-Language Model Inference},
  author    = {Zhang, Yuan and Fan, Chun-Kai and Ma, Junpeng and Zheng, Wenzhao and Huang, Tao and Cheng, Kuan and Gudovskiy, Denis A. and Okuno, Tomoyuki and Nakata, Yohei and Keutzer, Kurt and Zhang, Shanghang},
  booktitle = {ICML},
  year      = {2025},
  url       = {https://proceedings.mlr.press/v267/zhang25s.html}
}

@inproceedings{yang2025libramerging,
  title     = {{Libra-Merging}: Importance-redundancy and Pruning-merging Trade-off for Acceleration Plug-in in Large Vision-Language Model},
  author    = {Yang, Longrong and Shen, Dong and Cai, Chaoxiang and Chen, Kaibing and Yang, Fan and Gao, Tingting and Zhang, Di and Li, Xi},
  booktitle = {CVPR},
  year      = {2025},
  url       = {https://openaccess.thecvf.com/content/CVPR2025/html/Yang_Libra-Merging_Importance-redundancy_and_Pruning-merging_Trade-off_for_Acceleration_Plug-in_in_Large_CVPR_2025_paper.html}
}

@inproceedings{ye2025atpllava,
  title     = {{ATP-LLaVA}: Adaptive Token Pruning for Large Vision Language Models},
  author    = {Ye, Xubing and Gan, Yukang and Ge, Yixiao and Zhang, Xiao-Ping and Tang, Yansong},
  booktitle = {CVPR},
  year      = {2025},
  url       = {https://openaccess.thecvf.com/content/CVPR2025/html/Ye_ATP-LLaVA_Adaptive_Token_Pruning_for_Large_Vision_Language_Models_CVPR_2025_paper.html}
}

@inproceedings{gao2026quietprune,
  title     = {{QuietPrune}: Query-Guided Early Token Pruning for Vision-Language Models},
  author    = {Gao, Tianxiao and Zhao, Shanwei and Fang, Shuo and Zhu, Shiai and Ma, Chenguang},
  booktitle = {CVPR},
  year      = {2026},
  url       = {https://openaccess.thecvf.com/content/CVPR2026/html/Gao_QuietPrune_Query-Guided_Early_Token_Pruning_for_Vision-Language_Models_CVPR_2026_paper.html}
}

@inproceedings{li2026transprune,
  title     = {{TransPrune}: Token Transition Pruning for Efficient Large Vision-Language Model},
  author    = {Li, Ao and Duan, Yuxiang and Zhang, Jinghui and Ma, Congbo and Xie, Yutong and Carneiro, Gustavo and Yaqub, Mohammad and Wang, Hu},
  booktitle = {CVPR},
  year      = {2026},
  url       = {https://openaccess.thecvf.com/content/CVPR2026/html/Li_TransPrune_Token_Transition_Pruning_for_Efficient_Large_Vision-Language_Model_CVPR_2026_paper.html}
}

@inproceedings{sun2026ifprune,
  title     = {{IF-Prune}: Information-Flow Guided Token Pruning for Efficient Vision-Language Models},
  author    = {Sun, Guohao and Wang, Yufei and Ma, Sizhuo and Xie, Yuege and Cheng, Yuting and Tao, Zhiqiang and Wang, Jian},
  booktitle = {CVPR},
  year      = {2026},
  url       = {https://openaccess.thecvf.com/content/CVPR2026/html/Sun_IF-Prune_Information-Flow_Guided_Token_Pruning_for_Efficient_Vision-Language_Models_CVPR_2026_paper.html}
}

@inproceedings{zhang2026hybrid,
  title     = {Hybrid Token Compression for Vision-Language Models},
  author    = {Zhang, Jusheng and Guo, Xiaoyang and Cai, Kaitong and Lv, Qinhan and Fan, Yijia and Chai, Wenhao and Wang, Jian and Wang, Keze},
  booktitle = {CVPR},
  year      = {2026},
  url       = {https://openaccess.thecvf.com/content/CVPR2026/html/Zhang_Hybrid_Token_Compression_for_Vision-Language_Models_CVPR_2026_paper.html}
}

@inproceedings{ju2026forestprune,
  title     = {{ForestPrune}: High-ratio Visual Token Compression for Video Multimodal Large Language Models Via Spatial-Temporal Forest Modeling},
  author    = {Ju, Shaobo and Song, Baiyang and Chen, Tao and Zhang, Jiapeng and Wu, Qiong and Chang, Chao and Wang, Huaixi and Zhou, Yiyi and Ji, Rongrong},
  booktitle = {CVPR Findings},
  year      = {2026},
  url       = {https://openaccess.thecvf.com/content/CVPR2026F/html/Ju_ForestPrune_High-ratio_Visual_Token_Compression_for_Video_Multimodal_Large_Language_CVPRF_2026_paper.html}
}

@inproceedings{fu2025videomme,
  title     = {{Video-MME}: The First-Ever Comprehensive Evaluation Benchmark of Multi-modal {LLMs} in Video Analysis},
  author    = {Fu, Chaoyou and Dai, Yuhan and Luo, Yongdong and Li, Lei and Ren, Shuhuai and Zhang, Renrui and Wang, Zihan and Zhou, Chenyu and Shen, Yunhang and Zhang, Mengdan and others},
  booktitle = {CVPR},
  year      = {2025},
  url       = {https://arxiv.org/abs/2405.21075}
}

@inproceedings{li2024mvbench,
  title     = {{MVBench}: A Comprehensive Multi-modal Video Understanding Benchmark},
  author    = {Li, Kunchang and Wang, Yali and He, Yinan and Li, Yizhuo and Wang, Yi and Liu, Yi and Wang, Zun and Xu, Jilan and Chen, Guo and Luo, Ping and others},
  booktitle = {CVPR},
  year      = {2024}
}

@inproceedings{wu2024longvideobench,
  title     = {{LongVideoBench}: A Benchmark for Long-context Interleaved Video-Language Understanding},
  author    = {Wu, Haoning and Li, Dongxu and Chen, Bei and Li, Junnan},
  booktitle = {NeurIPS},
  year      = {2024}
}

@inproceedings{mangalam2023egoschema,
  title     = {{EgoSchema}: A Diagnostic Benchmark for Very Long-form Video Language Understanding},
  author    = {Mangalam, Karttikeya and Akshulakov, Raiymbek and Malik, Jitendra},
  booktitle = {NeurIPS},
  year      = {2023}
}

@inproceedings{zhou2025mlvu,
  title     = {{MLVU}: Benchmarking Multi-task Long Video Understanding},
  author    = {Zhou, Junjie and Shu, Yan and Zhao, Bo and Wu, Boya and Liang, Zhengyang and Xiao, Shitao and Qin, Minghao and Yang, Xi and Xiong, Yongping and Zhang, Bo and others},
  booktitle = {CVPR},
  year      = {2025}
}

@inproceedings{li2026aot,
  title     = {Token Reduction via Local and Global Contexts Optimization for Efficient Video Large Language Models},
  author    = {Li, Jinlong and Jiang, Liyuan and Zhang, Haonan and Sebe, Nicu},
  booktitle = {CVPR},
  year      = {2026},
  url       = {https://openaccess.thecvf.com/content/CVPR2026/html/Li_Token_Reduction_via_Local_and_Global_Contexts_Optimization_for_Efficient_CVPR_2026_paper.html}
}

\end{document}